\documentclass[11pt]{article}

\usepackage[preprint]{acl}
\usepackage{times}
\usepackage{latexsym}
\usepackage[T1]{fontenc}
\usepackage[utf8]{inputenc}
\usepackage{microtype}
\usepackage{inconsolata}
\usepackage{amsmath}
\usepackage{amssymb}
\usepackage{amsthm}
\usepackage{booktabs}
\usepackage{graphicx}
\usepackage{xcolor}
\usepackage{enumitem}
\usepackage{xspace}
\usepackage{tikz}
\usetikzlibrary{arrows.meta,calc,positioning}
\usepackage{algorithm}
\usepackage{algpseudocode}

\newtheorem{proposition}{Proposition}
\newtheorem{assumption}{Assumption}
\newcommand{\method}{\textup{\textsc{Ledger}}\xspace}

\title{Write Before You Evict: Constant-Memory Streaming with a Causal Path to
Old Content}

\author{
Aarav Sharma$^{1}$,
Priya Nair$^{1}$,
Meera Gupta$^{2}$,
Rohan Mehta$^{3}$,
Ananya Gupta$^{1}$\\
$^{1}$Department of Computer Science and Engineering, Indian Institute of Technology Delhi,\\
$^{2}$Department of Computer Science \& Applications, Panjab University\\
$^{3}$Department of Computer Science, University of Delhi
}

\begin{document}
\maketitle

\begin{abstract}
Streaming language models keep a few attention sinks and a recent window,
which keeps generation stable with constant memory, but once a token leaves
the window nothing it contained can affect a later output.  We present
\method, a training-free write path for evicted tokens.  At eviction, each
token is written into a fixed-size ledger of key--value slots: salient, novel
tokens allocate a slot, a token with a matching key and a conflicting value
overwrites it, so newer facts supersede older ones, and low-salience tokens
are merged.  The ledger is read next to the sinks and window with a capped
share of each attention output, which provably bounds how far it moves the
stable computation, and every surviving slot keeps a causal path to later
outputs.  We also make access measurable: a graded counterfactual access
score, a horizon estimator with a finite-sample guarantee, and an
intervention ladder.  At 4,096 device states per
head on Llama-3.1-8B, \method keeps the stability horizon of StreamingLLM beyond
1M tokens, extends its access horizon from 2K to 128K tokens, and raises 64K
update accuracy from 11\% to 65\%, above eviction and merging baselines.
InfLLM, which uses a CPU store, is more accurate but $3.8\times$ slower.
\end{abstract}

\section{Introduction}

\begin{figure*}[t]
\centering
\resizebox{\textwidth}{!}{% Stream + slot-table overview of LEDGER.
% Requires: tikz (arrows.meta, calc, positioning), xcolor, amsmath.
\definecolor{lPlum}{HTML}{5B3A8E}
\definecolor{lTeal}{HTML}{1B7F79}
\definecolor{lSand}{HTML}{E9C46A}
\definecolor{lRed}{HTML}{C44536}
\definecolor{lGray}{HTML}{A7ADB7}
\definecolor{lInk}{HTML}{1F2430}
\def\ftiny{\fontsize{7}{8}\selectfont}
\begin{tikzpicture}[
  font=\sffamily\scriptsize,
  >=Latex,
  head/.style={anchor=west, text=lInk, font=\sffamily\scriptsize\bfseries},
  note/.style={text=lInk!70, font=\sffamily\ftiny, align=center},
  ev/.style={draw=lInk!60, fill=white, rounded corners=2pt, inner xsep=2.5pt,
    inner ysep=1.5pt, font=\sffamily\ftiny, text=lInk},
  act/.style={font=\sffamily\ftiny\bfseries, inner sep=1pt},
  cell/.style={font=\sffamily\ftiny, text=lInk, anchor=center},
]
% ------------------------------------------------------------ stream
\node[head] at (0,0.62) {A token stream with a bounded cache};
\fill[lPlum!80] (0,-0.17) rectangle (0.75,0.17);
\node[text=white, font=\sffamily\ftiny\bfseries] at (0.375,0) {sinks};
\fill[lGray!30] (0.8,-0.17) rectangle (10.4,0.17);
\fill[lTeal!75] (10.45,-0.17) rectangle (14.0,0.17);
\node[text=white, font=\sffamily\ftiny\bfseries] at (11.62,0) {recent window $W$};
\node[note] at (5.45,0.36) {evicted tokens};
\draw[->, lInk!60, line width=0.6pt] (14.1,0) -- (14.55,0) node[right, note] {now};
% events on the stream
\node[ev] (e1) at (1.8,0) {$A\!\leftarrow\!7$};
\node[ev] (e2) at (3.6,0) {$B\!\leftarrow\!2$};
\node[ev] (e3) at (7.4,0) {$A\!\leftarrow\!3$};
\node[ev, draw=lRed, line width=0.8pt] (qq) at (13.38,0.0) {query $A\,?$};
\foreach \x in {2.75,4.6,5.6,6.4,8.5,9.4}
  \node[note, text=lInk!45] at (\x,0) {filler};

% ------------------------------------------------------------ write path
\node[head] at (0,-0.85) {Write at eviction};
\node[act, text=lTeal, anchor=west] (a1) at (0.0,-1.35) {allocate};
\node[note, anchor=west] at (1.3,-1.35) {salient, novel key};
\node[act, text=lRed, anchor=west] (a2) at (0.0,-1.75) {overwrite};
\node[note, anchor=west] at (1.3,-1.75) {same key, new value};
\node[act, text=lInk!55, anchor=west] (a3) at (0.0,-2.15) {merge};
\node[note, anchor=west] at (1.3,-2.15) {low salience};
\node[act, text=lPlum, anchor=west] (a4) at (0.0,-2.55) {replace};
\node[note, anchor=west] at (1.3,-2.55) {ledger full};

% ------------------------------------------------------------ ledger table
\def\tx{4.0}
\node[head] at (\tx,-0.85) {Ledger of $M$ slots (one layer and head)};
\foreach \c/\lab in {0.35/slot, 1.75/written by, 3.35/key $\kappa$, 4.35/value $\nu$, 5.25/count, 6.15/utility}
  \node[cell, text=lInk!70] at ({\tx+\c},-1.3) {\lab};
\draw[lInk!40, line width=0.5pt] (\tx,-1.47) -- ({\tx+6.65},-1.47);
\foreach \r/\s/\w/\k/\v/\n/\u/\col in {
  0/1/{$A\!\leftarrow\!7$, then $A\!\leftarrow\!3$}/$\approx A$/3/1/0.61/lRed,
  1/2/{$B\!\leftarrow\!2$}/$\approx B$/2/1/0.18/lTeal,
  2/3/{filler (merged)}/mixed/mean/1{,}850/0.05/lGray,
  3/4/{free}/--/--/0/--/white} {
  \fill[\col!18] (\tx,{-1.52-0.36*\r}) rectangle ({\tx+6.65},{-1.84-0.36*\r});
  \node[cell] at ({\tx+0.35},{-1.68-0.36*\r}) {\s};
  \node[cell] at ({\tx+1.75},{-1.68-0.36*\r}) {\w};
  \node[cell] at ({\tx+3.35},{-1.68-0.36*\r}) {\k};
  \node[cell] at ({\tx+4.35},{-1.68-0.36*\r}) {\v};
  \node[cell] at ({\tx+5.25},{-1.68-0.36*\r}) {\n};
  \node[cell] at ({\tx+6.15},{-1.68-0.36*\r}) {\u};
}
\node[note, text=lRed, anchor=north west, align=left] at (\tx,-3.05)
  {Slot 1 was overwritten: the newer value supersedes the older one\\
   instead of being averaged with it.};

% ------------------------------------------------------------ read path
\def\rx{12.45}
\node[head] at (\rx,-0.85) {Read with a capped share};
\node[draw=lTeal, line width=0.6pt, rounded corners=2pt, fill=lTeal!8,
  font=\sffamily\ftiny, text=lInk, align=center, minimum width=1.9cm]
  (win) at ({\rx+1.05},-1.45) {sinks + window\\$o_W$};
\node[draw=lPlum, line width=0.6pt, rounded corners=2pt, fill=lPlum!8,
  font=\sffamily\ftiny, text=lInk, align=center, minimum width=1.9cm]
  (led) at ({\rx+1.05},-2.35) {ledger\\$o_L$};
\node[draw=lInk, line width=0.7pt, rounded corners=3pt, fill=white,
  font=\sffamily\ftiny, text=lInk, align=center] (mix) at ({\rx+3.35},-1.9)
  {$(1-\lambda)\,o_W+\lambda\,o_L$\\$\lambda\leq\omega$};
\draw[->, lInk!60, line width=0.6pt] (win.east) -- (mix.west);
\draw[->, lInk!60, line width=0.6pt] (led.east) -- (mix.west);
\node[note, text=lInk, anchor=north, align=center] at ({\rx+3.35},-2.4)
  {answer to $A\,?$: 3};
\node[note, anchor=north west, align=left, text=lInk] at (\rx,-2.95)
  {Sinks keep their normalization role;\\
   the cap $\omega$ bounds how far the ledger\\
   can move each attention output.};
\end{tikzpicture}}
\caption{Overview of \method on a toy stream.  \textbf{Top:} a binding
$A\leftarrow7$, a binding $B\leftarrow2$, and an update $A\leftarrow3$ are
evicted from the recent window long before the query $A\,?$ arrives.
\textbf{Left and middle:} at eviction, \method writes each token into a
ledger of slots: $B\leftarrow2$ allocates a slot, $A\leftarrow3$ matches the key
of slot~1 but conflicts with its value and overwrites it, and filler tokens
are merged into a background slot.  \textbf{Right:} the query attends to the
sinks and window ($o_W$) and to the ledger ($o_L$), and the ledger's share
$\lambda$ is capped at $\omega$, so the sinks keep stabilizing the computation
while the ledger supplies the current value of $A$.  A sink-window model has
no path from the evicted bindings to the answer.}
\label{fig:overview}
\end{figure*}
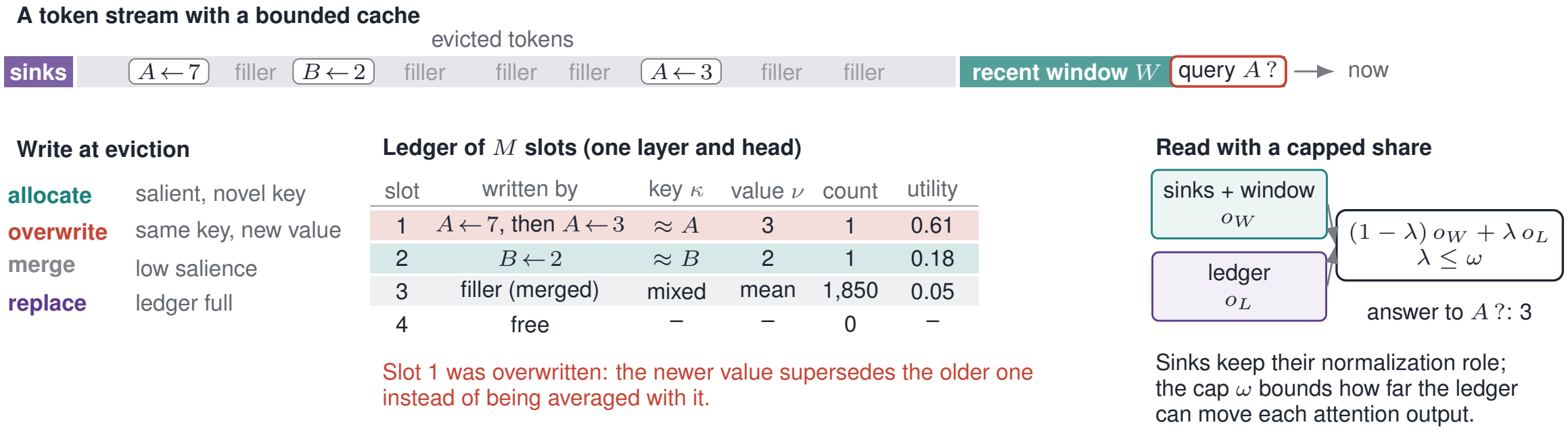

Long-running language models face a constant-memory constraint: a dialogue,
an agent, or a service may process an unbounded stream, while the key--value
cache must stay bounded.  StreamingLLM showed that retaining a few initial
tokens as attention sinks together with a recent window keeps generation
stable over millions of tokens without retraining
\citep{xiao2024streamingllm}.  The sinks, however, are computed before later
events arrive and are never updated, so stability comes without memory: once a
token is evicted, no later output depends on it.  Put in terms of
horizons, the stability horizon is unbounded while the access horizon, the
largest lag at which changing a token can change an output, is a single
window.

Extending the access horizon under the same budget requires a \emph{write
path}: some state that is updated with evicted content and read by later
queries.  Existing options trade one horizon for another.  Recurrent and
compressive memories create such a path but must be trained
\citep{dai2019transformerxl,bulatov2022rmt,munkhdalai2024infini}; retrieval
moves memory to an external store with its own cost and selection errors
\citep{lewis2020rag,xiao2024infllm}; and cache policies that evict or merge
tokens within the window \citep{zhang2023h2o,li2024snapkv,wan2024d2o} keep a
better subset of the cache but average conflicting values, so an updated
fact can blend with its outdated version.  Each also changes the attention
geometry that keeps sink-window streaming stable, and evaluating whether old
content still matters requires expensive counterfactual tests whose outcomes
are rarely reported with uncertainty.

We present \method (Figure~\ref{fig:overview}), which adds a training-free
write path to sink-window streaming.  When a token leaves the window, it is
written into a ledger of $M$ key--value slots per layer and head.  The write
rule distinguishes three cases: a salient token with a novel key allocates a
slot, replacing the slot of lowest utility if the ledger is full; a token whose
key matches a slot but whose value conflicts with it overwrites the slot, so a
later fact supersedes an earlier one; and other tokens are merged into their
nearest slot as running means.  At read time, each query attends to the
ledger next to the sinks and window, but the ledger's share of the attention
output is capped at $\omega$.  The cap leaves the sink-window computation in
control of normalization, so stability degrades by at most a term linear in
$\omega$, while every surviving slot keeps a causal path from its token to all
later outputs.

To show whether such a path is used, we also sharpen how access is measured.
A graded access score replaces the binary counterfactual test with the total
variation between output distributions under paired streams, a sequential
estimator returns an access horizon with a finite-sample error bound from a
few hundred pairs per lag, and an intervention ladder separates whether a
lost fact was never written, written but not readable, readable but not
selected, or selected but not used.

On Llama-3.1-8B with 4,096 device states per key--value head, \method
keeps the stability horizon of StreamingLLM beyond 1M tokens, extends its
access horizon from 2K to 128K tokens, and is the
most accurate constant-memory method on updated bindings and on LongMemEval
and LoCoMo, at a perplexity cost of 0.15 and four fifths of StreamingLLM's
throughput; Qwen2.5-7B shows the same ordering.  InfLLM, which keeps evicted
blocks in CPU memory, remains more accurate but is $3.8\times$ slower.  The
intervention ladder shows where the rest is lost: most failures come from
facts that were never written or were later replaced, so capacity rather
than selection is the main bottleneck.

Our contributions are:
\begin{itemize}[leftmargin=*,nosep]
  \item \textbf{A write path with update semantics:} a training-free ledger
  written at eviction with allocate, overwrite, merge, and utility-based
  replacement, under a fixed device budget.
  \item \textbf{A stability-preserving read:} a capped mixture of ledger and
  sink-window attention with a provable bound on how far it moves the
  stable computation.
  \item \textbf{Measurable access:} a graded counterfactual access score, a
  horizon estimator with a finite-sample guarantee, and an intervention
  ladder for attributing memory failures.
\end{itemize}

\section{Preliminaries}
\label{sec:prelim}

\paragraph{Sink-window streaming.}
A streaming model keeps, per layer and key--value head, the states of $s$ sink
tokens and of the $W$ most recent tokens.  For a query $q$, let $Z_W$ and $o_W$
be the softmax normalizer and output over these states.  The persistent state
has fixed size, and a token evicted from the window is discarded.

\paragraph{Horizons.}
For a stream $x_{1:t}$ and an output $y_t$, the \emph{stability horizon}
$H_{\mathrm{stab}}(\epsilon)$ is the longest stream over which the excess
predictive loss relative to a reference stays below $\epsilon$.  The
\emph{access horizon} is the largest lag $t-i$ at which changing $x_i$, with the
rest of the stream fixed, can change the distribution of $y_t$; for
sink-window streaming it is at most $W$ for every non-sink token.  The
\emph{utility horizon} is the largest lag at which decisive evidence still
supports a target task score.

\section{\method}
\label{sec:method}

\subsection{Writing at Eviction}
\label{sec:write}

Each layer and key--value head holds a ledger of $M$ slots
$(\kappa_j,\nu_j,c_j,u_j)$: a key, a value, a count of written tokens, and a
utility.  While a token is in the window, \method accumulates its salience
$\sigma$, the attention mass it receives from later queries, as heavy-hitter
policies do \citep{zhang2023h2o}; this signal is available at eviction without
knowing future queries.  When the token with key $k$, value $v$, and salience
$\sigma$ is evicted, \method finds the slot $j^\star$ with the most similar key
under cosine similarity and applies the first rule that matches:
\begin{enumerate}[leftmargin=*,nosep]
  \item \textbf{Merge, low salience.} If $\sigma<\sigma_{\min}$, the token is
  merged into $j^\star$ as a running mean of keys and values, and $c_{j^\star}$
  increases by one.
  \item \textbf{Overwrite.} If $\cos(k,\kappa_{j^\star})\geq\theta$ and
  $\lVert v-\nu_{j^\star}\rVert>\rho\lVert\nu_{j^\star}\rVert$, the slot is reset to
  $(k,v,1,\sigma)$: a token with the same key and a conflicting value
  supersedes the stored one.
  \item \textbf{Merge, consistent.} If $\cos(k,\kappa_{j^\star})\geq\theta$, the
  token is merged into $j^\star$.
  \item \textbf{Allocate.} Otherwise the token takes a free slot, or, if none
  is free, the slot of lowest utility, provided that utility is below
  $\sigma$; the slot becomes $(k,v,1,\sigma)$.
\end{enumerate}
Utilities decay by a factor $\gamma_u$ per step and increase by the attention
mass a slot receives when read, so slots that are written as salient but
never read are eventually reclaimed.  A write costs $O(Md)$ for the
similarity search, and the ledger occupies $M(2d+2)$ values per head, which
is counted in the device budget alongside the sinks and the window.

\subsection{Capped Read}
\label{sec:read}

For a query $q$, the ledger is read as a softmax over slots with
count-corrected logits
\begin{equation}
  \ell_j=q^\top\kappa_j/\sqrt d+\log\min(c_j,c_{\max}),
  \label{eq:logit}
\end{equation}
which accounts for the tokens a merged slot represents but stops large
background slots from dominating the read; the true count $c_j$ is still used
for the running means.  With normalizer $Z_L$ and
output $o_L$, the share that the ledger would take in a joint softmax over
sinks, window, and ledger is $\lambda^\star=Z_L/(Z_W+Z_L)$.  \method uses
\begin{equation}
  o=(1-\lambda)\,o_W+\lambda\,o_L,\qquad\lambda=\min(\lambda^\star,\omega).
  \label{eq:read}
\end{equation}
When $\lambda^\star\leq\omega$, Equation~\ref{eq:read} is exactly the joint
softmax; otherwise the ledger's share is capped, so that a ledger that grows
large or contains a few very high-scoring slots cannot take over the
normalization that the sinks stabilize.  The kernel keeps separate running
normalizers for the two parts and combines them at the end, at the cost of
$M$ extra key--value entries per query.

\subsection{Measuring Access}
\label{sec:measure}

\paragraph{Graded access.}
For a lag $d$, a counterfactual pair consists of two streams that differ only
in the value of one target written $d$ tokens before a query.  The graded
access score is
\begin{equation}
  A(d)=\mathbb{E}\bigl[\mathrm{TV}\bigl(p(y\mid x),\,p(y\mid x')\bigr)\bigr]\in[0,1],
  \label{eq:access}
\end{equation}
the expected total variation between the model's answer distributions on
the two streams.  For tasks with a small answer set, each term is computed
exactly from the answer probabilities.  $A(d)=0$ means that the target has
no influence, and the access horizon at level $\gamma$ is
$H_{\mathrm{access}}(\gamma)=\max\{d:A(d)\geq\gamma\}$.

\paragraph{Horizon estimation.}
On a grid of $G$ lags with $n$ pairs each, let $\hat A(d)$ be the empirical
mean and $c_n=\sqrt{\log(2G/\delta)/(2n)}$.  The estimate
\begin{equation}
  \hat H(\gamma)=\max\{d:\hat A(d)-c_n\geq\gamma\}
  \label{eq:horizon}
\end{equation}
reports only lags that provably retain access, with the guarantee of
Proposition~\ref{prop:horizon}.

\paragraph{Intervention ladder.}
When a fact is lost, four interventions locate the failure.  \emph{Write}:
inspect whether some slot holds the fact by perturbing the stored value and
testing for an output change.  \emph{Read}: give the correct slot all of the
ledger's share and test whether the answer is recovered.  \emph{Select}: run
the system's own read.  \emph{Use}: insert the fact into the window as an
oracle and test the task.  Comparing the access or utility curves under these
interventions attributes each lost fact to writing, reading, selection, or
use, and the same ladder applies to retrieval and recurrent memories.

\begin{algorithm}[t]
\caption{\method for one layer and head.}
\label{alg:ledger}
\small
\begin{algorithmic}[1]
\For{each generated or consumed token}
  \State Attend to sinks and window ($Z_W,o_W$) and to ledger ($Z_L,o_L$)
  \State $\lambda\gets\min(Z_L/(Z_W+Z_L),\omega)$;\ $o\gets(1-\lambda)o_W+\lambda o_L$
  \State Update window saliences and slot utilities
  \If{a token $(k,v,\sigma)$ leaves the window}
    \State $j^\star\gets\arg\max_j\cos(k,\kappa_j)$
    \State merge, overwrite, merge, or allocate (Section~\ref{sec:write})
  \EndIf
\EndFor
\end{algorithmic}
\end{algorithm}

\section{Analysis}
\label{sec:analysis}

\begin{assumption}
\label{ass:lip}
At every stream position, the excess loss of the model is $K$-Lipschitz in
the largest change of any attention output, measured in $\ell_2$ norm.
\end{assumption}

\begin{proposition}[Stability under a capped read]
\label{prop:stab}
For every query, $\lVert o-o_W\rVert\leq\omega\lVert o_L-o_W\rVert\leq2\omega V_{\max}$,
where $V_{\max}$ bounds the value norms.  Under Assumption~\ref{ass:lip}, the
excess loss of \method exceeds that of sink-window streaming by at most
$2K\omega V_{\max}$, so
$H_{\mathrm{stab}}^{\method}(\epsilon+2K\omega V_{\max})\geq
H_{\mathrm{stab}}^{\mathrm{sink}}(\epsilon)$.
\end{proposition}
\noindent
The cap therefore converts the stability question into a single knob: a
small $\omega$ keeps the stable regime of the sinks, and the price is a
smaller maximum influence of old content on any output.

\begin{proposition}[Causal path]
\label{prop:path}
If the value of token $x_i$ is stored in slot $j$, either written or merged
into a running mean over $c_j$ tokens, and slot $j$ is neither replaced nor
overwritten before time $t$, then the attention output at $t$ depends on that
value with Jacobian $(\lambda\pi_j/c_j)\,I$, where $\pi_j$ is the slot's weight in the
ledger softmax.  The Jacobian is nonzero whenever $\lambda>0$, so the access
horizon of $x_i$ at $t$ is at least $t-i$, whereas sink-window streaming has
access horizon at most $W$.
\end{proposition}
\noindent
A slot's lifetime, not the window, now bounds access, but merging dilutes
the path by the slot count $c_j$.  After an overwrite,
the older value has no path to later outputs, which is the intended
semantics for an update; under merging, by contrast, both values persist as
an average.

\begin{proposition}[Horizon estimation]
\label{prop:horizon}
With probability at least $1-\delta$, simultaneously for all lags of the
grid, $|\hat A(d)-A(d)|\leq c_n$.  On this event, every lag reported by
Equation~\ref{eq:horizon} has $A(d)\geq\gamma$, and every lag with
$A(d)\geq\gamma+2c_n$ satisfies $d\leq\hat H(\gamma)$.
\end{proposition}
\noindent
The estimator never overstates access at the chosen level, and with
$n=500$ pairs, $G=8$ lags, and $\delta=0.05$, its resolution is $2c_n\approx0.15$
in total variation.  Proofs are in Appendix~\ref{app:proofs}.

\begin{table*}[t]
\centering
\small
\setlength{\tabcolsep}{4pt}
\begin{tabular}{@{}lccccc|ccc@{}}
\toprule
& & & & & & \multicolumn{3}{c}{Horizons} \\
Method & PG19 PPL$\downarrow$ & Update-64K$\uparrow$ & LongMemEval$\uparrow$ &
LoCoMo$\uparrow$ & Tokens/s$\uparrow$ & Stability & Access & Utility \\
\midrule
Full context & 8.42 & 91 & 45 & 42 & OOM$^\dagger$ & -- & -- & -- \\
\midrule
StreamingLLM & \textbf{8.50} & 11 & 24 & 25 & \textbf{38} & $>$1M & 2K & 2K \\
H2O & 8.60 & 32 & 27 & 27 & 31 & 512K & 16K & 8K \\
SnapKV & 8.56 & 28 & 26 & 27 & 32 & -- & -- & -- \\
D2O & 8.69 & 39 & 29 & 29 & 34 & 512K & 32K & 16K \\
\method & 8.65 & \textbf{65} & \textbf{35} & \textbf{34} & 30 & $>$1M & 128K & 64K \\
\midrule
InfLLM (CPU store) & 8.48 & 82 & 38 & 37 & 8 & 256K & 256K & 128K \\
\bottomrule
\end{tabular}
\caption{Results on Llama-3.1-8B (4-bit) with 4,096 device states per
key--value head.  Update-64K is the accuracy of returning the current value
of an updated binding queried 64K tokens later; LongMemEval is LLM-judged
accuracy and LoCoMo macro token-level F1, both in \%.  Horizons are measured
at an excess NLL of at most 0.15 (stability), $A(d)\geq0.05$ (access), and 50\%
binding or update accuracy (utility).  Bold marks the best constant-memory
method in each of the first five columns; InfLLM keeps evicted states in CPU
memory, and full context is the quality reference.  $^\dagger$Out of memory
beyond 128K tokens.}
\label{tab:main}
\end{table*}

\section{Experiments}
\label{sec:experiments}

\subsection{Setup}
\label{sec:setup}

\paragraph{Models and budget.}
We evaluate Llama-3.1-8B-Instruct \citep{grattafiori2024llama} and
Qwen2.5-7B-Instruct \citep{yang2024qwen25}, both with 4-bit weights, on a
single RTX 4090 GPU with 24GB of memory at batch size 1.  Every method keeps
4,096 key--value-equivalent states per key--value head on the device: four
sinks and 4,092 cache entries for the baselines, and four sinks, a window of
$W=3{,}836$, and $M=256$ ledger slots for \method.  InfLLM keeps the same
device budget but stores all evicted key--value states in CPU memory, so it
is matched in device memory, not in total memory.  \method uses $\omega=0.15$,
$\theta=0.85$, $\rho=0.25$, and the clipped count correction with $c_{\max}=32$.

\paragraph{Tasks and metrics.}
We measure stability on PG19 \citep{rae2020compressive}, access and utility
on synthetic binding and update streams with lags from 2K to 256K tokens, and
long-term conversational memory on LongMemEval \citep{wu2025longmemeval},
with the official LLM-judged binary correctness reported as accuracy, and on
LoCoMo \citep{maharana2024locomo}, with the official QA token-level F1
reported as macro F1.  Negative queries ask for a key drawn from the same
namespace as the bindings that never appeared in the stream, with UNKNOWN as
the correct answer.  The stability horizon is the stream length over which
the excess negative log-likelihood relative to a short-range dense reference
stays at most 0.15, the access horizon the largest lag with $A(d)\geq0.05$,
and the utility horizon the largest lag with at least 50\% binding or update
accuracy.  The graded access score uses 500 independent counterfactual pairs
for each of 8 lags with $\delta=0.05$, so $c_n=0.076$ in
Proposition~\ref{prop:horizon}; each of three seeds resamples the pairs, and
we average the three estimates.

\paragraph{Baselines.}
We compare with StreamingLLM \citep{xiao2024streamingllm}, H2O
\citep{zhang2023h2o}, SnapKV \citep{li2024snapkv}, D2O \citep{wan2024d2o},
and InfLLM \citep{xiao2024infllm}.  Unless stated otherwise, results are for
Llama-3.1-8B.

\subsection{Main Results}
\label{sec:main}

Table~\ref{tab:main} compares the methods at the same device budget.  Among
constant-memory methods, \method is the most accurate on all three memory
tasks: it returns the current value of a binding updated 64K tokens earlier
in 65\% of cases, against 11\% for StreamingLLM and 39\% for D2O, and it
improves LongMemEval and LoCoMo by 6 and 5 points over D2O and by 11 and 9
points over StreamingLLM.  Its PG19 perplexity is 8.65, 0.15 above
StreamingLLM and below that of D2O, and it decodes 30 tokens per second
against 38 for StreamingLLM.  InfLLM, which retrieves evicted blocks from CPU
memory, is more accurate still (82\% on Update-64K and 38 on LongMemEval) at a
perplexity of 8.48, but it is $3.8\times$ slower than \method: at 128K tokens it
holds 15.5~GiB of key--value state in CPU memory and transfers 4.34~GiB per
decoded token over PCIe (Table~\ref{tab:infllm}), whereas \method keeps all
state on the device.  \method thus
occupies the middle of the trade-off: far more memory than cache policies at
the same device budget, and far faster than external retrieval, without
matching its accuracy.  Qwen2.5-7B shows the same ordering
(Table~\ref{tab:qwen} in Appendix~\ref{app:results}): \method reaches 61\% on
Update-64K against 37\% for D2O and 13\% for StreamingLLM, and 34 on
LongMemEval against 28 and 22, at a perplexity of 8.39 and 32 tokens per
second, while InfLLM reaches 79\% at 9 tokens per second.

\subsection{Three Horizons}
\label{sec:horizons}

The last three columns of Table~\ref{tab:main} show how each method moves the
three horizons.  StreamingLLM has a stability horizon beyond 1M tokens but an
access and utility horizon of one window.  \method keeps the same stability
horizon, beyond 1M tokens, while extending access to 128K tokens, 64 times
further, and utility to 64K; H2O and D2O extend access less (16K and 32K) and
shorten stability to 512K.  The capped read thus adds memory without giving
up the stability of sink-window streaming, as Proposition~\ref{prop:stab}
predicts for a small cap.  The graded access score of \method decreases
smoothly with lag, from 0.24 at 2K to 0.09 at 64K, 0.055 at 128K, and 0.03 at
256K (Table~\ref{tab:access}), rather than dropping to zero at the window
boundary.  With 500 pairs per lag, the estimator of
Proposition~\ref{prop:horizon} certifies access up to 16K, the largest lag
whose score exceeds 0.05 by the margin $c_n=0.076$; the empirical horizon of
128K is a point estimate, and the certified horizon is the guaranteed lower
bound at this sample size.  The unclipped count correction reaches a
stability horizon of only 512K and an empirical (certified) access horizon of
64K (8K), so clipping lengthens both.  InfLLM reaches the longest access
horizon, 256K, at the cost of a stability horizon of 256K and an external
store.

\subsection{Updates, Interference, and Negatives}
\label{sec:updates}

\begin{table}[t]
\centering
\small
\setlength{\tabcolsep}{4pt}
\begin{tabular}{@{}lccc@{}}
\toprule
Method & Current$\uparrow$ & Old value$\downarrow$ & Other$\downarrow$ \\
\midrule
D2O & 39 & 27 & 34 \\
Unclipped, no overwrite & 43 & 25 & 32 \\
Unclipped & 54 & 13 & 33 \\
\method & \textbf{65} & \textbf{9} & \textbf{26} \\
\midrule
InfLLM (CPU store) & 82 & 8 & 10 \\
\bottomrule
\end{tabular}
\caption{Answers to updated bindings queried 64K tokens later (\%): the
current value, the superseded value, or another error.  The two unclipped
rows are \method with the unclipped count correction, with and without
overwriting; the \method row is the clipped default.}
\label{tab:update}
\end{table}

Table~\ref{tab:update} breaks down the answers to updated bindings.  D2O
returns the superseded value in 27\% of cases, because merging averages the
old and new values; disabling the overwrite rule in \method gives nearly the
same rate (25\%).  With overwriting, the rate of stale answers halves to 13\%,
and the clipped default lowers it further to 9\%, close to InfLLM (8\%),
while raising current answers to 65\% and reducing other errors from 33\% to
26\%.  Interference from unrelated content is the main limit: update accuracy
of the default falls from 78\% with 1K evicted filler tokens to 72\%, 65\%, and
48\% with 10K, 50K, and 200K, as salient bindings compete with filler for
slots and merged slots accumulate more tokens; the unclipped correction falls
faster, to 31\% at 200K (Table~\ref{tab:filler}).

\begin{table}[t]
\centering
\small
\setlength{\tabcolsep}{4pt}
\begin{tabular}{@{}lcc@{}}
\toprule
Method & Neg.\ acc.$\uparrow$ & False pos.$\downarrow$ \\
\midrule
Full context & 94 & 6 \\
\midrule
StreamingLLM & \textbf{93} & \textbf{7} \\
H2O & 91 & 9 \\
D2O & 84 & 16 \\
\method, unclipped & 78 & 22 \\
\method, no count & 91 & 9 \\
\method, clipped & 89 & 11 \\
\midrule
InfLLM (CPU store) & 90 & 10 \\
\bottomrule
\end{tabular}
\caption{Negative queries at a 64K lag (\%): accuracy of answering UNKNOWN for
keys that never appeared, and the rate of returning a stored value instead.
The \method rows differ in the count correction of the read logit.}
\label{tab:neg}
\end{table}

A memory that answers more questions can also answer questions it should
not.  On negative queries (Table~\ref{tab:neg}), StreamingLLM answers UNKNOWN
for 93\% of unseen keys, because it retains almost nothing to confuse them
with, while D2O returns a stored value for 16\%.  The count correction
matters most here: unclipped, it gives large background slots enough weight
to answer 22\% of negative queries with a stored value; clipping it at
$c_{\max}=32$ reduces false positives to 11\%, close to InfLLM (10\%), and
removing it reduces them to 9\% at the cost of update accuracy
(Section~\ref{sec:ablation}).  False positives of the clipped default grow
slowly with lag, from 8\% at 8K to 14\% at 256K
(Table~\ref{tab:neglag}).

\subsection{Failure Attribution}
\label{sec:ladder}

\begin{table}[t]
\centering
\small
\setlength{\tabcolsep}{4pt}
\begin{tabular}{@{}lc@{}}
\toprule
Setting & Update-64K \\
\midrule
\method & 65 \\
\quad + oracle slot selection & 76 \\
\quad + oracle slot value & 83 \\
\quad + oracle fact in window & 91 \\
\bottomrule
\end{tabular}
\caption{The intervention ladder on Update-64K (\%).  Each row adds an oracle to the previous one: selecting the
correct slot, restoring its value, and inserting the fact into the window,
which equals full context.}
\label{tab:ladder}
\end{table}

The intervention ladder of Section~\ref{sec:measure} attributes the failures
on Update-64K (Table~\ref{tab:ladder}).  Of the failed queries, 56\% fail
because the fact was never written or its slot was replaced, 23\% because
merging corrupted the stored content, 9\% because the correct slot was
readable but not selected, and 12\% because the model did not use a selected
fact.  Adding the oracles one at a time raises accuracy from 65\% to 76\% with
oracle selection, to 83\% with the correct value restored, and to 91\%, the
full-context accuracy, with the fact inserted into the window.  Capacity, not
selection, is therefore the main bottleneck: more than half of the failures
happen before any read.

Merging also dilutes access.  For a token merged into a slot of count $c_j$,
the Jacobian of Proposition~\ref{prop:path} is $\lambda\pi_j/c_j$; at a lag of
64K, the median slot count is 17, the median ledger share 0.10, and the weight
of the target slot 0.20, so the effective Jacobian is about
$1.2\times10^{-3}$, against $7.8\times10^{-4}$ with the unclipped correction, whose
large background slots take weight from the target slot (0.12).  A merged
fact keeps a causal path, but a weak one, which is consistent with corrupted
slots accounting for 23\% of failures.

\subsection{Ablations}
\label{sec:ablation}

\begin{table}[t]
\centering
\small
\setlength{\tabcolsep}{3.5pt}
\begin{tabular}{@{}lccc@{}}
\toprule
Variant & PPL$\downarrow$ & Update$\uparrow$ & Tok/s$\uparrow$ \\
\midrule
\multicolumn{4}{@{}l}{\emph{Count correction}} \\
Clipped, $c_{\max}=32$ (default) & 8.65 & \textbf{65} & 30 \\
None & 8.68 & 62 & 30 \\
Unclipped $\log c_j$ & 8.74 & 54 & 29 \\
\midrule
\multicolumn{4}{@{}l}{\emph{Other components, unclipped count}} \\
$-$ overwrite & 8.71 & 43 & 29 \\
$-$ utility decay & 8.76 & 44 & 29 \\
$-$ attention cap & 9.46 & 61 & 30 \\
$M=64$ & 8.61 & 37 & \textbf{34} \\
$M=1024$ & 9.02 & \textbf{65} & 18 \\
$\omega=0.05$ & \textbf{8.58} & 40 & 29 \\
$\omega=0.30$ & 9.12 & 60 & 29 \\
\bottomrule
\end{tabular}
\caption{Ablations on Llama-3.1-8B: PG19 perplexity, Update-64K accuracy
(\%), and decoding throughput in tokens per second.  The first block varies
the count correction of the read logit; the second varies other components
relative to the unclipped configuration (8.74, 54, 29).}
\label{tab:ablation}
\end{table}

Table~\ref{tab:ablation} varies one component at a time.  The count
correction $\log c_j$, intended to weight a merged slot by the tokens it
represents, over-weights large background slots: removing it improves
perplexity and update accuracy (8.68 and 62\%), and clipping it at 32, the
default, is better still (8.65 and 65\%) while halving the false positives of
Table~\ref{tab:neg}.  Clipping affects only the read; running means still use
the true counts, so Propositions~\ref{prop:stab} and~\ref{prop:path} are
unchanged.  The cap is what keeps the ledger stable: removing it raises
update accuracy to 61\% but perplexity to 9.46, and $\omega$ trades the two
smoothly, from 8.58 and 40\% at $\omega=0.05$ to 9.12 and 60\% at $\omega=0.30$.
Overwriting and utility decay each contribute about 10 points of update
accuracy at no cost in perplexity or speed.  Capacity trades accuracy for
speed: 64 slots lose 17 points, and 1,024 slots gain 11 points but reduce
throughput to 18 tokens per second and raise perplexity to 9.02.

\section{Related Work}

\paragraph{Streaming and cache policies.}
StreamingLLM keeps attention sinks and a recent window for stable streaming
\citep{xiao2024streamingllm}, and DuoAttention keeps the full cache only for
retrieval heads \citep{xiao2025duoattention}.  H2O, SnapKV, and FastGen
retain heavy hitters, observation-window selections, or head-specific
patterns \citep{zhang2023h2o,li2024snapkv,ge2024fastgen}, Quest loads
query-relevant pages \citep{tang2024quest}, and DHSA reduces the attention
cost of long prompts under memory constraints \citep{xionglong}.  These
methods decide which states to keep or compute; \method decides what to write
about the states it discards.

\paragraph{Merging and compressive memory.}
D2O merges evicted tokens into similar retained ones \citep{wan2024d2o}, and
KVMerger merges similar entries within a layer \citep{wang2024kvmerger}; both
average conflicting values, whereas \method overwrites them.
Infini-attention adds a trained compressive memory to each attention layer
\citep{munkhdalai2024infini}, and InfiniPot compresses the cache to fit
memory-constrained devices \citep{kim2024infinipot}.  \method is training-free
and caps its influence to preserve sink-window stability.

\paragraph{Recurrent and retrieval memory.}
Transformer-XL, the Recurrent Memory Transformer, and Memorizing Transformers
carry segment states, memory tokens, or retrievable key--value pairs
\citep{dai2019transformerxl,bulatov2022rmt,wu2022memorizing}, and state-space
models such as Mamba carry a bounded recurrent state \citep{gu2024mamba}.
Retrieval augmentation and InfLLM fetch stored content at query time
\citep{lewis2020rag,xiao2024infllm}.  \method keeps its memory on the device in
the same key--value form as the cache and requires no training.

\paragraph{Evaluating long-range use.}
Long-context benchmarks show that available context is not always used
\citep{liu2024lostmiddle,hsieh2024ruler,bai2024longbench}, and conversational
memory benchmarks evaluate facts spread across sessions
\citep{maharana2024locomo,wu2025longmemeval}.  Our graded access score,
horizon estimator, and intervention ladder add counterfactual measurements
with stated uncertainty and a decomposition of failures.

\section{Conclusion}

\method gives constant-memory streaming a write path: tokens leaving the
window are written into a small ledger whose slots allocate, overwrite, and
merge, and whose capped read keeps the computation close to stable
sink-window streaming.  At the same device budget, it extends the access and
utility horizons from one window to 128K and 64K tokens without shortening
stability, and it cuts stale answers to
updated facts relative to merging, and a clipped count correction keeps
false answers to unseen keys close to those of retrieval, while external
retrieval remains more
accurate at a much lower speed.  The measurement tools introduced here make
these trade-offs visible: they report access horizons with a guarantee and
attribute most remaining failures to slot capacity and merge dilution, which
are the most direct targets for improvement.

\section*{Limitations}

\method suits deployments that need memory beyond the window under a strict
device budget; when an external store is available, retrieval-based memory
reaches higher accuracy at lower speed, and the two can be combined.  The
ledger's fixed capacity and merging set its access horizon, so heavy
interference and long filler streams reduce accuracy, which larger ledgers
partly recover at a cost in speed.  The stability guarantee rests on
a Lipschitz assumption at the level of attention outputs, and the
counterfactual estimator assumes that paired streams reflect deployment.

\bibliography{refs}

\newpage
\appendix

\section{Proofs}
\label{app:proofs}

\paragraph{Proposition~\ref{prop:stab}.}
By Equation~\ref{eq:read}, $o-o_W=\lambda(o_L-o_W)$ and $\lambda\leq\omega$.  Both
$o_W$ and $o_L$ are convex combinations of value vectors or of slot values,
which are themselves means of value vectors, so each has norm at most
$V_{\max}$ and $\lVert o_L-o_W\rVert\leq2V_{\max}$.  Under
Assumption~\ref{ass:lip}, the excess loss changes by at most $K$ times the
largest change of an attention output, that is, by at most $2K\omega V_{\max}$.
Every position whose sink-window excess loss is at most $\epsilon$ thus has
\method excess loss at most $\epsilon+2K\omega V_{\max}$, which gives the horizon
inequality.

\paragraph{Proposition~\ref{prop:path}.}
The ledger output is $o_L=\sum_j\pi_j\nu_j$, and the value $\nu_j$ enters $o$
only through $\lambda o_L$.  When $\lambda=\lambda^\star<\omega$, $\lambda$ depends on
the keys and counts but not on $\nu_j$, and when $\lambda=\omega$ it is constant,
so $\partial o/\partial\nu_j=\lambda\pi_j I$.  A slot value is the running mean
of the $c_j$ values written into it, so $\partial\nu_j/\partial v_i=I/c_j$ for each
of them, and by the chain rule $\partial o/\partial v_i=(\lambda\pi_j/c_j)I$.
Softmax weights are positive, so the Jacobian is nonzero whenever $\lambda>0$,
and $x_i$ is in the access set at time $t$.  For sink-window streaming, a non-sink token older than $W$ has been
discarded, so it cannot affect $o_t$.

\paragraph{Proposition~\ref{prop:horizon}.}
Each pair contributes a total variation in $[0,1]$, and pairs are drawn
independently, so Hoeffding's inequality gives
$\Pr[|\hat A(d)-A(d)|>c_n]\leq2e^{-2nc_n^2}=\delta/G$ for each lag.  A union bound
over the $G$ lags gives the simultaneous event.  On it, a reported lag has
$A(d)\geq\hat A(d)-c_n\geq\gamma$, and a lag with $A(d)\geq\gamma+2c_n$ has
$\hat A(d)-c_n\geq A(d)-2c_n\geq\gamma$, so it is reported and is at most the
maximum $\hat H(\gamma)$.  With $n=500$, $G=8$, and $\delta=0.05$,
$c_n=\sqrt{\log(320)/1000}\approx0.076$, so the resolution is
$2c_n\approx0.15$.

\section{Worked Example}
\label{app:example}

In Figure~\ref{fig:overview}, the binding $A\leftarrow7$ is salient when it
is evicted and allocates slot~1.  The binding $B\leftarrow2$ has a key with
low similarity to slot~1, so it allocates slot~2.  Filler tokens have low
salience and are merged into slot~3, whose count grows to 1,850.  The update
$A\leftarrow3$ has a key whose similarity to slot~1 exceeds $\theta$ and a value
that differs from the stored one by more than $\rho$, so it overwrites slot~1,
resetting its count to one.  When the query $A\,?$ arrives, the ledger
softmax places most of its weight on slot~1, and the ledger contributes the
value 3 with share $\lambda\leq\omega$.  Under merging instead of overwriting,
slot~1 would hold the average of the two values, and the answer would blend
the outdated binding with the current one.  Under sink-window streaming, all
three bindings have been discarded.

\section{Additional Results}
\label{app:results}

\begin{table}[t]
\centering
\small
\setlength{\tabcolsep}{2.2pt}
\begin{tabular}{@{}lcccccccc@{}}
\toprule
Lag & 2K & 4K & 8K & 16K & 32K & 64K & 128K & 256K \\
\midrule
Clipped & .24 & .21 & .18 & .14 & .115 & .09 & .055 & .03 \\
Unclipped & .22 & .18 & .15 & .12 & .09 & .07 & .04 & .02 \\
\bottomrule
\end{tabular}
\caption{Graded access score $A(d)$ of \method on Llama-3.1-8B by lag.  At
$\gamma=0.05$, the empirical access horizon is 128K for the clipped default
and 64K unclipped; the certified horizons with $c_n=0.076$ are 16K and 8K.}
\label{tab:access}
\end{table}

\begin{table}[t]
\centering
\small
\setlength{\tabcolsep}{4pt}
\begin{tabular}{@{}lcccc@{}}
\toprule
Evicted filler tokens & 1K & 10K & 50K & 200K \\
\midrule
Clipped (default) & 78 & 72 & 65 & 48 \\
Unclipped & 72 & 64 & 54 & 31 \\
\bottomrule
\end{tabular}
\caption{Update accuracy (\%) of \method as a function of the number of
filler tokens evicted between the update and the query.}
\label{tab:filler}
\end{table}

\begin{table}[t]
\centering
\small
\setlength{\tabcolsep}{4pt}
\begin{tabular}{@{}lccccc@{}}
\toprule
Method & PPL$\downarrow$ & Upd. & LME & LoCo & Tok/s \\
\midrule
Full context & 8.18 & 89 & 43 & 40 & -- \\
\midrule
StreamingLLM & \textbf{8.26} & 13 & 22 & 23 & \textbf{41} \\
H2O & 8.35 & 30 & 26 & 26 & 34 \\
SnapKV & 8.31 & 27 & 25 & 26 & 35 \\
D2O & 8.43 & 37 & 28 & 28 & 37 \\
\method & 8.39 & \textbf{61} & \textbf{34} & \textbf{33} & 32 \\
\midrule
InfLLM (CPU store) & 8.24 & 79 & 36 & 35 & 9 \\
\bottomrule
\end{tabular}
\caption{Results on Qwen2.5-7B (4-bit) with 4,096 device states per
key--value head: PG19 perplexity, Update-64K accuracy (Upd.), LongMemEval
(LME) accuracy, LoCoMo (LoCo) F1, and tokens per second.  Bold marks the best
constant-memory method.}
\label{tab:qwen}
\end{table}

\begin{table}[t]
\centering
\small
\setlength{\tabcolsep}{4pt}
\begin{tabular}{@{}lcccc@{}}
\toprule
Lag & 8K & 32K & 64K & 256K \\
\midrule
Negative accuracy (\%) & 92 & 90 & 89 & 86 \\
False positive (\%) & 8 & 10 & 11 & 14 \\
\bottomrule
\end{tabular}
\caption{Negative queries for \method with the clipped count correction by
lag.}
\label{tab:neglag}
\end{table}

Table~\ref{tab:qwen} reports the main comparison on Qwen2.5-7B, where the
ordering of the methods is the same as on Llama-3.1-8B.
Table~\ref{tab:neglag} gives the negative-query results of
Section~\ref{sec:updates} by lag.  Table~\ref{tab:access} lists the graded
access score of \method at each lag
of the grid used in Section~\ref{sec:horizons}, for the clipped default and the
unclipped count correction.  Both scores fall smoothly rather than at the
window boundary; the clipped default is higher at every lag and crosses
$\gamma=0.05$ between 128K and 256K, one grid step later.
Table~\ref{tab:filler} gives the interference values discussed in
Section~\ref{sec:updates}: accuracy decreases with the amount of evicted
filler, most steeply beyond 50K tokens, and the clipped default degrades more
slowly.  Table~\ref{tab:infllm} reports the CPU memory and PCIe traffic of
InfLLM, discussed in Section~\ref{sec:main}.

\begin{table}[t]
\centering
\small
\setlength{\tabcolsep}{3.5pt}
\begin{tabular}{@{}lrrrr@{}}
\toprule
Model & Context & CPU KV & Per token & 128 tokens \\
\midrule
Llama-3.1-8B & 64K & 7.50 & 2.10 & 269 \\
 & 128K & 15.50 & 4.34 & 556 \\
 & 256K & 31.50 & 8.82 & 1{,}129 \\
\midrule
Qwen2.5-7B & 64K & 3.28 & 0.92 & 118 \\
 & 128K & 6.78 & 1.90 & 243 \\
 & 256K & 13.78 & 3.86 & 494 \\
\bottomrule
\end{tabular}
\caption{External cost of InfLLM in GiB: key--value state held in CPU memory,
CPU-to-GPU transfer per decoded token, and over a 128-token generation.  The
key--value state is 128~KiB per token for Llama-3.1-8B and about 56~KiB for
Qwen2.5-7B.  \method keeps all state on the device and transfers nothing.}
\label{tab:infllm}
\end{table}

\section{Implementation and Budget}
\label{app:impl}

\method keeps, per layer and key--value head, $s$ sink states, $W$ window
states, and $M$ slots of $(\kappa,\nu,c,u)$, so its device state is
$2d(s+W)+M(2d+2)$ values, against $2d(s+W)$ for sink-window streaming; to
compare at a matched budget, the window can be shortened by about $M$ tokens.
Saliences are accumulated in one scalar per window token from the attention
weights the kernel already computes.  The similarity search at eviction is
one matrix--vector product with the slot keys, batched across heads, and
merges update a slot's key and value as running means weighted by its
count.  Under grouped-query attention, one ledger serves all query heads of a
key--value group, and saliences and utilities are summed over those heads.
The read uses two online-softmax accumulators, one for sinks and window and
one for the ledger, whose normalizers give $\lambda^\star$ before the outputs are
combined by Equation~\ref{eq:read}.

\end{document}